\documentclass[11pt,a4paper]{article}
\usepackage[margin=1in,includefoot]{geometry}
\usepackage{amsmath,amssymb,graphicx,booktabs,array,xcolor,threeparttable,longtable,changepage,xurl,tikz,float}
\usetikzlibrary{arrows.meta,positioning,shapes.geometric,calc}
\newlength{\extralength}
\newcolumntype{L}[1]{>{\raggedright\arraybackslash}p{#1}}

\title{Mobile 3-D Facial Phenotyping for Severe Obstructive Sleep Apnea: Prediction Model Development and Repeatability Assessment}
\author{Cheney Tsai, Ethan Ma, Yung-Chang Ma, and Jheng-he Jhuang\\[2mm]
\small AirwayAI Medical Technology Co., Ltd., New Taipei City, Taiwan\\
\small Correspondence: cheney@drbreaths.com}
\date{}
\begin{document}
\maketitle
\begin{abstract}
Mobile depth cameras provide a practical approach to craniofacial phenotyping for obstructive sleep apnea (OSA) screening research. We developed an integrated facial and clinical prediction system for severe OSA (apnea--hypopnea index [AHI] $>30$ events/h) and evaluated its deployed multiview inputs in a separate repeat-scan audit. The retrospective development matrix included 255 patients with linked polysomnography. Complete-system AUROC averaged 0.811 across 15 patient-level random splits and reached 0.778 in a PSG/report-date-forward development comparison. In a matched sensitivity analysis, discrimination was comparable to a retrained clinical stack across random splits (0.824 versus 0.829), with a higher AUROC in the later-period assessment (0.787 versus 0.745; exploratory paired 95\% interval for the difference, $-0.042$ to $+0.129$). The later group informed development, and incremental discrimination remains exploratory. In the repeat-scan audit of 10 people and 153 scans, all 12 audit-matched deployed multiview inputs passed exploratory point-estimate screens, and one passed both confidence-limit gates. These results support the technical feasibility of integrating mobile 3-D facial measurements with clinical predictors for severe-OSA discrimination and provide a quantitative foundation for independent evaluation of incremental value and repeat-acquisition performance.
\end{abstract}
\medskip
\section{Introduction}
Polysomnography (PSG) measures sleep-disordered breathing but is resource intensive. The American Academy of Sleep Medicine identifies PSG as a standard diagnostic test and advises against using questionnaires or prediction algorithms alone to diagnose OSA without PSG or technically adequate home sleep apnea testing~\cite{kapur2017}. An inexpensive screening score could help prioritize confirmatory testing, provided that it is evaluated against PSG and is robust to the way images are acquired. Surface craniofacial anatomy is a plausible source of risk information: a narrow or retruded mandibular region and adjacent soft tissue can influence upper-airway geometry, while obesity and neck size affect soft-tissue loading. A surface scan is not a direct measurement of the pharyngeal airway, however, and cannot replace PSG.

Previous facial-OSA studies have evaluated dedicated 3-D photography, geometric morphometrics, and image-based prediction using different endpoints and assessment designs~\cite{eastwood2020,hanif2021,monna2022,he2023,gao2024}. CT-derived representations may also include skeletal and airway information unavailable to mobile surface scans~\cite{zhang2023}. Table~\ref{tab:prior} places these reports alongside the present study without ranking their headline results: accuracy for AHI $\geq5$, continuous-AHI error, and AUROC for AHI $>30$ are different outcomes, and internal random partitions do not test the same acquisition-period contrast. We therefore evaluate the complete mobile system against a retrained clinical model on matched patients, complementing system-level discrimination with a direct comparison of prediction performance.

Mobile acquisition introduces a second empirical question: how consistently are the measurements used by the model reproduced across scans? Prior work quantified landmark reannotation on existing 3-D images and smartphone-versus-reference agreement~\cite{eastwood2020,andrews2023,mamede2025}. A TrueDepth-enabled app study compared regional surface errors after one scan per device per patient~\cite{tangthaweesuk2025}. These assessments differ from reacquisition repeatability of the derived inputs actually consumed by an OSA model. View, scan completeness, and measurement source can affect those inputs, while missing measurements can change the prediction route. A discrimination estimate does not answer this measurement question; conversely, a repeatability estimate does not quantify predictive gain. The gap between point estimates and confidence-bound gates matters because ten people can provide many scans but still limited precision about between-person reliability.

We address these questions through a retrospective development study and a separate repeat-scan audit. The primary analysis evaluates the implemented AHI $>30$ model under repeated patient-level random splits and a PSG/report-date-forward development comparison. A matched-split sensitivity analysis compares the complete system with retrained clinical-only models. The audit traces deployed multiview inputs to repeatability estimates from 10 people and 153 scans; it does not estimate prediction stability across rescans or feature-by-feature predictive gain. By linking the deployed input columns to model evaluation and a separate measurement audit, this study provides a practical framework for assessing the discrimination and measurement properties of integrated mobile facial phenotyping systems. Participant selection, predictor handling, and the two evaluation settings are reported separately~\cite{strobe2007,tripod2024}.

\begin{table}[htbp]\centering\caption{Selected facial or 3-D OSA studies: endpoint, modality, and validation design.}\label{tab:prior}\footnotesize
\begin{adjustwidth}{-\extralength}{0cm}\begin{threeparttable}\renewcommand{\arraystretch}{1.13}\setlength{\tabcolsep}{4pt}\begin{tabular}{L{1.10in}L{1.40in}L{1.20in}L{1.65in}}\toprule
Study / acquisition & Reported endpoint and result & Validation design & Comparison boundary \\\midrule
Eastwood et al.~\cite{eastwood2020}; dedicated 3-D, $n=400$ & AHI $\geq5$: accuracy 91\% & Severity-balanced sample; internal classification analysis & Accuracy is not AUROC; device and endpoint differ. \\
Hanif et al.~\cite{hanif2021}; 3-D, 11 clinics, $n=1366$ & Continuous AHI: MAE 11.38/h, $r=0.40$ & 10-fold cross-validation across collected patients & Multicenter recruitment is not a reported center-held-out test. \\
Monna et al.~\cite{monna2022}; 3-D, $n=267$ & AHI $\geq15$: AUROC 0.75 with anthropometrics & Internal four-fold nested cross-validation & Dedicated scanner; different endpoint. \\
Su et al.~\cite{su2023}; frontal 2-D + clinical, $n=280$ & AHI $\geq5$: AUROC 0.780 fused; 0.749 clinical & Five-fold cross-validation & Relevant clinical-fusion contrast; endpoint and design differ. \\
He et al.~\cite{he2022}; five-view 2-D, $n=393$ & AHI $\geq5$: 0.916; $\geq15$: 0.812 & Random train/validation/test & Endpoint-specific AUROCs must remain separate. \\
He et al.~\cite{he2023}; frontal/profile 2-D, $n=530$ & AHI $\geq5$: AUROC 0.881 & Random train/validation/test & Not AHI $>30$ discrimination. \\
Zhang et al.~\cite{zhang2023}; CT views, $n=300$ & AHI $\geq10$: AUROC 0.882 & Five-fold cross-validation & CT bone/airway information is unavailable to surface scans. \\
Park et al.~\cite{park2025}; photo + questionnaire, $n=426$ analyzed & AHI $\geq15$: combined AUROC 0.972; photo-only 0.857 & Random undersampling, then internal test set & Balanced case mix and combined inputs; not photo-only 0.972. \\
Yoo et al.~\cite{yoo2026}; 2-D + cephalogram + clinical, $n=710$ & Moderate/severe vs normal/mild: AUROC 0.859 & Five-fold CV plus holdout test & No temporal or external separation established in abstract. \\
Present study; mobile TrueDepth + clinical, $n=255$ & AHI $>30$: random mean 0.811; time-forward 0.778 & Repeated patient splits; 191 earlier fit $\rightarrow$ 64 later-period assessment & Both are development assessments, not prospective confirmation. \\\bottomrule
\end{tabular}\begin{tablenotes}\item Different endpoints, case mix, devices, train sizes, and validation designs preclude a numerical ranking.\end{tablenotes}\end{threeparttable}\end{adjustwidth}\end{table}

\section{Materials and Methods}
\subsection{Study design and participants}
This was a retrospective model-development analysis of patients with linked PSG and mobile face-scan or clinical data. The archived source matrix contained 286 rows, of which 255 met the documented eligibility rules of a valid PSG AHI and a PSG/report date within the development window ending in the first half of 2026. These are analytic-matrix counts, not the numbers approached or consenting; earlier recruitment and source-level exclusions could not be fully reconstructed. The date field came from PSG reports and legacy tables and is not a verified face-scan date for every patient. The source-table identity and SHA-256 digest are retained in the controlled research record. Patient identifiers and dates were used for linkage and splitting, not as model predictors. Assessment splits separated patient identities rather than frames or scans. The study and its historical model-selection process were not preregistered.

The primary implemented endpoint was $Y_{30}=\mathbb{1}(\mathrm{AHI}>30\,\mathrm{events/h})$. No included development patient had AHI exactly 30, so the distinction from $\mathrm{AHI}\geq30$ did not alter these labels; exactly 30 remains negative under the implemented contract. AHI was abstracted from site-provided PSG reports or clinical source tables without independent rescoring. The laboratory hypopnea-scoring convention was not established from the retained study records. Paired scan and PSG dates could be parsed for 45 of 255 records from one source and were recorded as the same calendar day; intervals for the remaining records were not established. This partial date coverage does not establish a uniform acquisition protocol.

The approved V1 protocol associated with TMU-JIRB N202501030 describes smartphone frontal and profile craniofacial imaging, basic clinical and sleep-questionnaire data, and PSG-derived AHI. Its stated principal comparison was an app-derived snoring index against PSG AHI. The present facial-model analysis of AHI $>30$ is reported as exploratory, not as that prespecified principal comparison. Ethics approval and consent for the linked PSG and face-scan analysis and the separate repeat-scan analysis are described below.

\subsection{Prediction and measurement targets}
The prediction analyses estimate complete-system discrimination and, separately, the paired difference from a retrained clinical comparator. For an assessment set $V_k$, AUROC gives half credit to tied positive--negative score pairs; the within-design contrast is $\widehat{\Delta}_k=\widehat{\mathrm{AUROC}}_{V_k}(S_{\mathrm{complete}})-\widehat{\mathrm{AUROC}}_{V_k}(S_{\mathrm{clinical}})$. This is a contrast between implemented prediction systems, not an isolated causal effect of facial anatomy, because their inputs and route structures differ.

The fixed complete-system score can change its high-risk rule when four shape inputs are incomplete. Its AUROC consequently pools positive--negative pairs evaluated within the same availability route and across different routes; the contributions depend on class-specific input availability and cross-route score comparability. Route-conditioned pair concordances were not estimated reliably in this study. The repeat-scan audit estimates reproducibility of individual deployed measurements using an intraclass correlation (ICC) and relative median absolute deviation (MAD) in a separate group. Linking a deployed input to an audit estimate identifies its measurement evidence; it does not provide a paired feature-level estimate of repeatability and predictive gain.

\subsection{Predictor acquisition and feature construction}
Clinical predictors were age, sex, body mass index (BMI), neck circumference, height, weight, and Epworth Sleepiness Scale (ESS) total score. Facial predictors were derived from mobile depth-camera acquisitions. Where native Vertex2D was available, frontal-frame ranking used its landmark symmetry, midline alignment, relative nose displacement, and eye/mouth line tilt; older sources required a separate, source-aware extraction path. Sharing a final feature name does not establish numerical equivalence between those sources. The classifier consumes ordered derived measurements, not raw images, vertices, or frame sequences.

The documented acquisition instructions recommended even light, upright posture, portrait capture at 30--50 cm, and camera height near the neck--mandibular line. A continuous side--frontal--side sweep prioritized jaw and neck visibility; repeats were allowed. Adherence to these instructions and device/app versions were not established for every acquisition.

\subsection{Candidate representation and version boundaries}
A native 1,220-vertex extractor processed 40 scans (1,604 frames). Fifteen indexed, 15 regional, and two frozen corrected measurements define 32 quantities per frame. Each receives two consensus summaries (median and trimmed mean), two dispersion summaries (IQR and MAD), and four ordered summaries. This yields $32\times(2+2+4)=256$ descriptors: 64 static, 64 dispersion, and 128 ordered. Regional PC2/PC3 fractions summarize within-frame covariance; they are not learned patient embeddings. Generation establishes neither repeatability nor AHI utility. The exported graph has only 31 inputs.

Facial measurements span several geometric families. Frontal geometry uses landmark-distance ratios, including jaw width/face width, with sine/cosine encoding of angles. Three-point Coffee geometry uses $d/u$, $\sqrt A/u$, and angle sine/cosine on a 2.5-D plane. A common pixel-scale factor cancels; point mismatch, depth error, and out-of-plane pose do not.

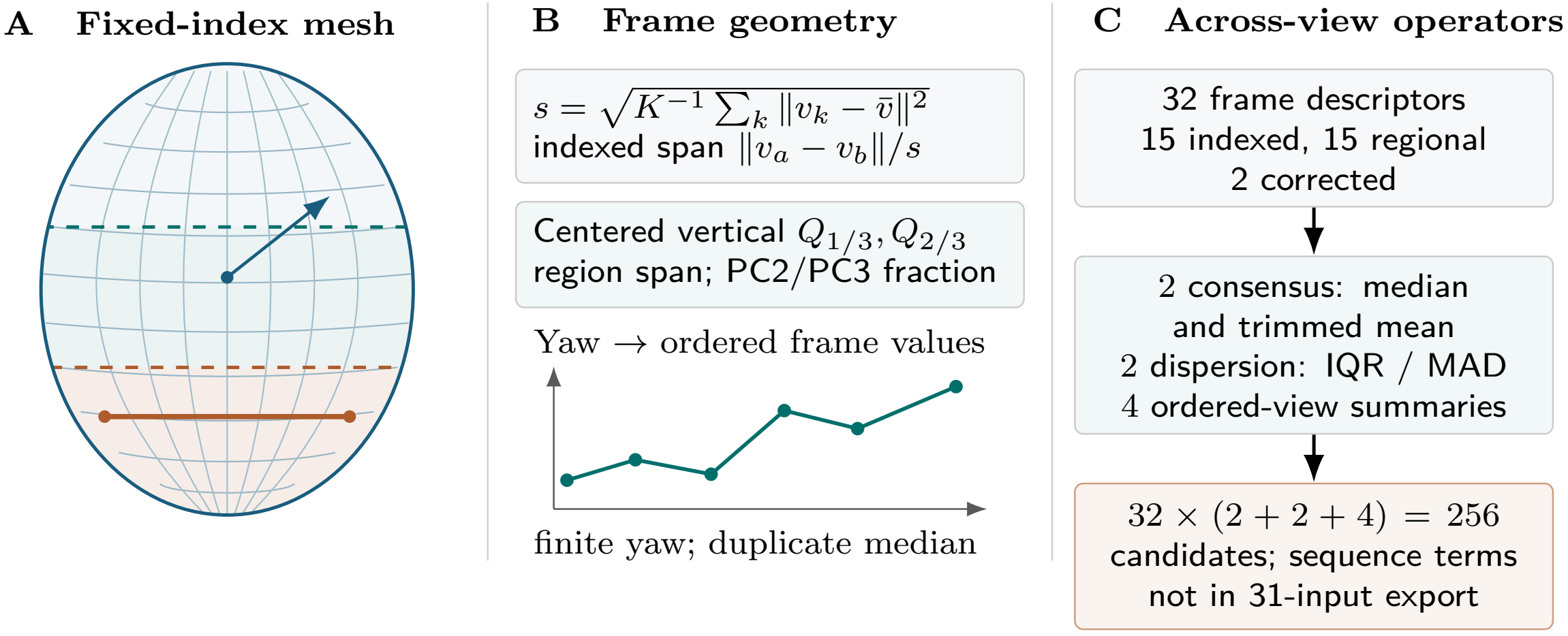
\begin{figure}[H]\centering
\resizebox{0.98\linewidth}{!}{
\begin{tikzpicture}[x=1cm,y=1cm,font=\sffamily\scriptsize,>=Latex]
\definecolor{meshblue}{RGB}{25,92,126}
\definecolor{meshgreen}{RGB}{0,111,107}
\definecolor{meshrust}{RGB}{174,92,45}
\draw[black!18] (4.22,0)--(4.22,4.65) (8.92,0)--(8.92,4.65);
\node[anchor=west,font=\bfseries\scriptsize] at (.05,4.48) {A\quad Fixed-index mesh};
\node[anchor=west,font=\bfseries\scriptsize] at (4.45,4.48) {B\quad Frame geometry};
\node[anchor=west,font=\bfseries\scriptsize] at (9.12,4.48) {C\quad Across-view operators};

\begin{scope}[shift={(2.05,2.26)}]
  \clip (0,0) ellipse (1.55 and 1.88);
  \fill[meshblue!5] (-1.7,.52) rectangle (1.7,2.0);
  \fill[meshgreen!8] (-1.7,-.65) rectangle (1.7,.52);
  \fill[meshrust!11] (-1.7,-2.0) rectangle (1.7,-.65);
  \foreach \yy/\rr in {1.55/.68,1.22/1.03,.87/1.31,.52/1.45,.13/1.54,-.28/1.51,-.65/1.42,-1.02/1.22,-1.36/.90,-1.62/.56}
    {\draw[meshblue!45,line width=.35pt] (-\rr,\yy) .. controls (-.45,\yy-.10) and (.45,\yy-.10) .. (\rr,\yy);}
  \foreach \xx in {-1.2,-.8,-.4,0,.4,.8,1.2}
    {\draw[meshblue!40,line width=.35pt] (\xx*0.34,1.82) .. controls (\xx*1.20,.45) and (\xx*1.04,-.8) .. (\xx*0.15,-1.88);}
  \draw[dashed,meshgreen,line width=.8pt] (-1.55,.52)--(1.55,.52);
  \draw[dashed,meshrust,line width=.8pt] (-1.48,-.65)--(1.48,-.65);
  \draw[line width=1.25pt,meshrust] (-1.02,-1.06)--(1.02,-1.06);
  \fill[meshrust] (-1.02,-1.06) circle (1.5pt) (1.02,-1.06) circle (1.5pt);
  \fill[meshblue] (0,.1) circle (1.5pt);
  \draw[->,meshblue,line width=.75pt] (0,.1)--(.86,.78);
\end{scope}
\draw[meshblue,line width=.8pt] (2.05,2.26) ellipse (1.55 and 1.88);

\node[draw=black!20,fill=meshblue!4,rounded corners=2pt,text width=3.95cm,align=left,inner sep=4pt] at (6.57,3.62)
 {$s=\sqrt{K^{-1}\sum_k\|v_k-\bar v\|^2}$\\indexed span $\|v_a-v_b\|/s$};
\node[draw=black!20,fill=meshgreen!5,rounded corners=2pt,text width=3.95cm,align=left,inner sep=4pt] at (6.57,2.55)
 {Centered vertical $Q_{1/3},Q_{2/3}$\\region span; PC2/PC3 fraction};
\node[anchor=west,font=\scriptsize,text=black] at (4.47,1.83) {Yaw $\rightarrow$ ordered frame values};
\draw[->,black!65] (4.77,.43)--(8.38,.43);
\draw[->,black!65] (4.77,.43)--(4.77,1.62);
\draw[meshgreen,line width=.9pt] (4.88,.67)--(5.45,.84)--(6.08,.72)--(6.69,1.25)--(7.30,1.10)--(8.12,1.45);
\foreach \xx/\yy in {4.88/.67,5.45/.84,6.08/.72,6.69/1.25,7.30/1.10,8.12/1.45}
  {\fill[meshgreen] (\xx,\yy) circle (1.6pt);}
\node[anchor=west,font=\scriptsize,text=black] at (4.47,.13) {finite yaw; duplicate median};

\node[draw=black!20,fill=meshblue!4,rounded corners=2pt,text width=3.7cm,align=center,inner sep=4pt,anchor=north] (base) at (11.10,4.10)
 {32 frame descriptors\\15 indexed, 15 regional\\2 corrected};
\node[draw=black!20,fill=meshgreen!5,rounded corners=2pt,text width=3.7cm,align=center,inner sep=4pt,below=4mm of base] (ops)
 {$2$ consensus: median\\and trimmed mean\\$2$ dispersion: IQR / MAD\\$4$ ordered-view summaries};
\node[draw=meshrust!60,fill=meshrust!7,rounded corners=2pt,text width=3.7cm,align=center,inner sep=4pt,below=4mm of ops] (total)
 {$32\times(2+2+4)=256$\\candidates; sequence terms\\not in 31-input export};
\draw[->,thick] (base.south)--(ops.north);
\draw[->,thick] (ops.south)--(total.north);
\end{tikzpicture}}
\caption{Fixed-index mesh computation, shown as a vector schematic without patient imagery. Panel A draws representative support lines rather than the device's native vertex coordinates or signed anatomical landmarks; the two horizontal cuts are coordinate quantiles, not anatomical facial thirds. Panel B defines frame RMS scaling, normalized indexed distances, regional summaries and yaw-aware ordered values. Panel C shows the 32-per-frame by eight-operator construction; the 256 candidates were not all selected or validated, and sequence terms do not enter the exported 31-input graph. Implementation-specific point mappings remain in the controlled software contract.}\label{fig:geometry}
\end{figure}

Indexed distances were divided by each frame's root-mean-square vertex radius; vertical-coordinate quantiles defined computational regions, not validated facial thirds. Regional covariance fractions and frame median/trimmed-mean consensus remain sensitive to unequal yaw sampling (Figure~\ref{fig:geometry}). Two selected quantities received repeat-anchored nuisance correction before aggregation. For target $z$, auxiliary geometry $q$, reference $q_0$, and coefficient $\beta$,
\begin{equation}z^{\star}=T(z)-[T(q)-q_0]^\top\beta .\label{eq:correction}\end{equation}
Targets arose from earlier outcome-informed discovery. Three repeat-scan people supplied within-person median-centered changes; only the correction-coefficient estimation omitted AHI. Leave-one-subject-out (LOSO) folds informed recipe choice before freezing. This does not validate the full panel. The manuscript describes the measurement principle and audit boundaries; the controlled software contract retains implementation-specific point mappings and fitted constants.

The log-scale route fitted standardized ridge slopes; the robust route retained a gated Huber slope after estimator comparison. LOSO-selected recipes lack independent correction validation. At inference, $\beta$ and $q_0$ remain fixed.

Three ordered-yaw operators collapsed duplicate yaw positions and interpolated eligible values to a fixed grid; a fourth slope used original frame order, not degrees per unit yaw. Later sequence registries were separate versions. No learned sequence encoder or ordered descriptor enters the 31-input export.

\begin{figure}[H]\centering
\resizebox{0.98\linewidth}{!}{
\begin{tikzpicture}[x=1cm,y=1cm,>=Latex,font=\sffamily\small,
 box/.style={draw=black!55,rounded corners=2pt,fill=white,align=center,inner sep=5pt},
 pale/.style={box,fill=black!3}]
\node[box,text width=3.3cm,minimum height=2.4cm] (input) at (1.9,2.75)
 {\textbf{31 ordered inputs}\\7 clinical; 10 frontal/Coffee; 13 multiview static; 1 provenance code};
\node[pale,text width=3.45cm,minimum height=2.4cm] (branches) at (6.05,2.75)
 {\textbf{Two model branches}\\reliability-weighted high-risk route and clinical/static gradient boosting};
\node[box,text width=3.3cm,minimum height=2.4cm] (output) at (10.28,2.75)
 {\textbf{One AHI $>30$ score}\\training-side OOF interaction and fixed nonnegative combination};
\draw[->,thick] (input) -- (branches);
\draw[->,thick] (branches) -- (output);
\node[pale,text width=5.15cm,below=0.75cm of input,xshift=1.1cm] (route)
 {\textbf{Availability rule:} incomplete shape inputs activate a calibrated clinical route; face masking can change the rule.};
\node[pale,text width=5.15cm,below=0.75cm of output,xshift=-1.08cm] (eval)
 {\textbf{Development assessments:} repeated patient splits and earlier versus later PSG/report-dated records.};
\draw[->] (input.south) -- (route.north);
\draw[->] (output.south) -- (eval.north);
\end{tikzpicture}}
\caption{Current model and evaluation topology. The 31 ordered inputs include clinical, frontal, Coffee and multiview-static measurements and an acquisition-source indicator. The severe-OSA score combines a reliability-weighted ranker, a feature-availability route, boosted trees and an out-of-fold (OOF) interaction layer. The chronological comparison uses the available PSG/report-derived date, not a verified scan date for every patient. Sequence descriptors are not exported.}\label{fig:feature}
\end{figure}
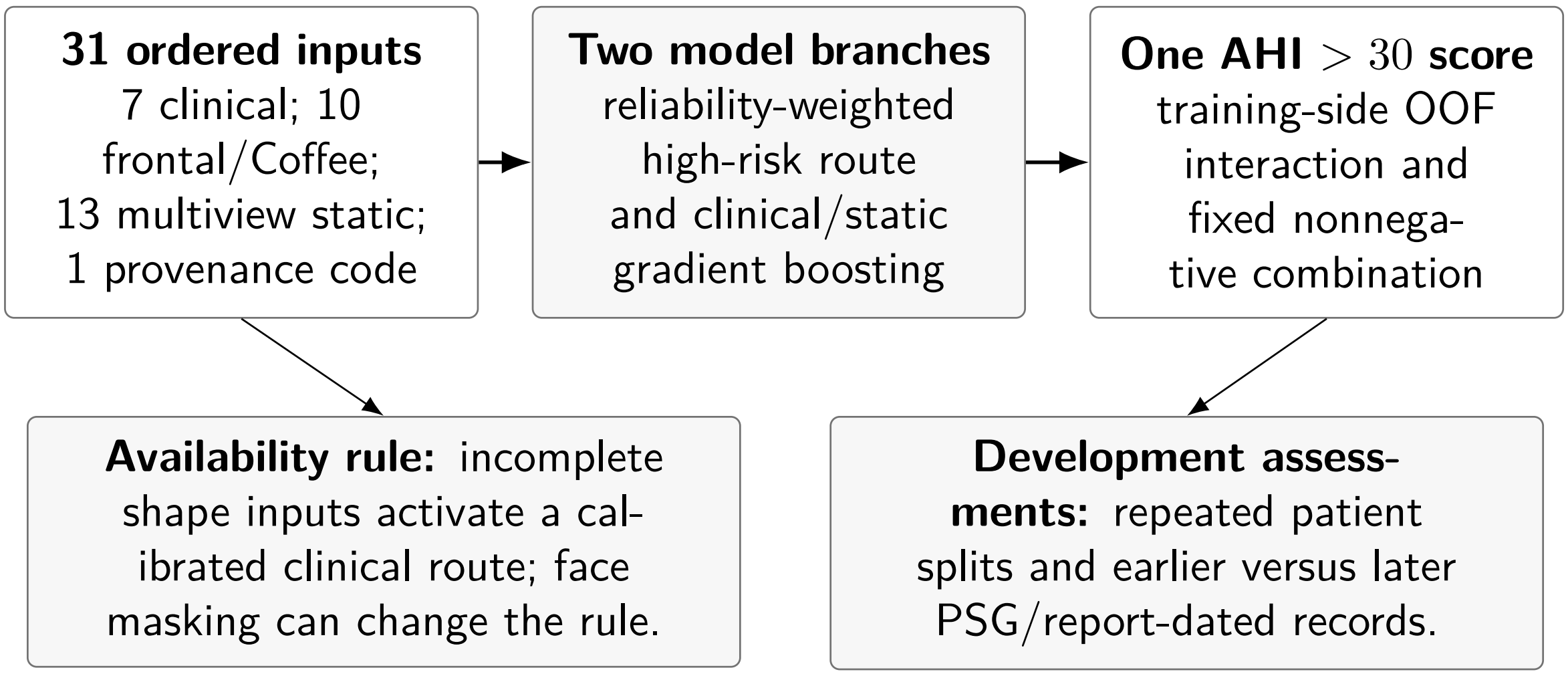

\subsection{Cross-scan reliability and source-concordance checks}
The exploratory audit used a one-way random-effects, single-measurement ICC(1,1) computed with unequal scan counts per person. For each feature, relative repeat MAD was the median of within-person median absolute deviations divided by the interquartile range of person-level medians. The source registry requested 1,000 person-cluster bootstrap draws: sampled person copies retained their finite scan values, and nonfinite draws, including those with a near-zero between-person IQR, were excluded before percentile limits were computed. The descriptive point screen used bootstrap-median ICC $\geq0.50$ and bootstrap-median relative MAD $\leq0.50$. The stricter confidence-limit gate required the ICC 2.5th-percentile lower limit $\geq0.50$ \emph{and} the relative-MAD 97.5th-percentile upper limit $\leq0.50$. These are separate, per-column limits; no multiplicity adjustment or simultaneous coverage claim across the 12 columns was made. The thresholds are exploratory engineering criteria. Acquisition intervals and device strata were not verified in the retained aggregate registry, so the audit does not establish a defined within-day, between-day, or cross-device setting.

The separate three-person correction series estimated coefficients without AHI, while its LOSO outputs informed recipe selection. This is distinct from the 10-person, 153-scan deployed-panel audit. The latter supplied reliability summaries used in model development: its participants are separate from the prediction cohort, but its gate counts are not independent confirmation of the weighting recipe. Neither series independently validates the final prediction model.

Frontal, Coffee, multiview-static and sequence registries have distinct provenance. Of 13 deployed multiview-static inputs, 12 had matched audit estimates; one passed both gates. This does not establish cross-source interchangeability~\cite{andrews2023,mamede2025}.

Vertex2D and legacy indices retained separate extraction paths. A paired same-frame equivalence study was not available for the deployed frontal and Coffee inputs; shared feature names were not taken as evidence of numerical interchangeability.

\subsection{Feature selection and reliability-based scaling}
Source/quality checks and finite coverage informed candidate inclusion. Representative deployed facial measurements include the mandibular-to-face width ratio, a normalized three-point Coffee area, an RMS-normalized indexed mesh distance, a corrected lower-face ratio, and a lower-region covariance-fraction summary. These examples represent measurement families, rather than an importance ranking. Five recipes and four shape-route inputs arose from earlier outcome-informed development and were not reselected within each outer split.

Reliability factors combine the bootstrap-median ICC, one minus the bootstrap-median relative MAD, and the empirical joint-gate pass probability. Each component is clipped to the unit interval; the square root of their product is floored at a small positive value, raised to a recipe-specific exponent, and normalized to mean one across the selected facial features. These factors multiply preprocessed facial design columns before fitting the pairwise rankers and are applied identically during prediction. They provide relative scaling: weights can be above or below one, an exponent of zero gives equal weights, and clipping a negative ICC does not impose hard exclusion. An absent or nonfinite reliability-registry entry is an error rather than silently assigned a favorable weight; a finite low-reliability estimate remains eligible for a small weight. Thus the confidence-limit gate is an audit screen, not a post hoc feature-deletion rule. Reliability summaries and recipe choices were fixed in the reported assessments; training-arm preprocessing and supervised ranker parameters were refitted. Exact point mappings and fitted constants are retained in the controlled software contract.

\subsection{Missing predictors and model input contract}
The ONNX graph accepts one row of 31 ordered floating-point features and returns a model-estimated score for AHI $>30$ plus three component scores; its output has not been independently validated as an individual's absolute risk. The 31 inputs include seven clinical variables, ten frontal/Coffee measurements, thirteen multiview static measurements, and one acquisition-source indicator. An unavailable measurement is supplied as IEEE NaN. Training-side imputation and model transformations are fitted within each training fold. Missingness is not replaced with another patient's face or a synthetic measurement. The high-risk component has a feature-availability route; a complete four-feature shape panel activates a morphology-assisted path, whereas incomplete shape inputs activate an ESS-and-sex calibrated path. This routing behavior is part of the model and is tested separately because feature masking changes more than the amount of facial information.

\subsection{Model development}
The high-risk branch combines a reliability-weighted ranker, calibration, and a shape classifier when its required measurements are present; otherwise it uses a calibrated clinical route. A second branch fits gradient-boosted trees to clinical and static measurements~\cite{xgboost2016}. Training-side out-of-fold (OOF) branch predictions train a low-dimensional interaction layer. The delivered severe-OSA probability-scale score is a fixed nonnegative combination of branch and interaction scores; its weights were selected during earlier development, not independently optimized in the reported evaluation. Calibration for individual clinical risk has not been established. Neither branch is face-only, so fusion cannot isolate facial value. Aggregate evidence streams appear in Figure~\ref{fig:evidence}.

\subsection{Evaluation and statistical analysis}
The principal repeated-random analysis comprised 15 patient-level stratified splits: five draws at each of 25\%, 33\%, and 40\% held-out fractions. The three split generators used seeds 20260923, 20360926, and 20460929, respectively. Fold-specific imputation, scaling, supervised rankers, calibrators, and stacking were refitted on each training arm. Previously chosen feature definitions, repeat-scan correction contracts, reliability summaries, and candidate recipes were held fixed rather than rediscovered inside every outer split. Their historical selection uncertainty is therefore absent from these AUROCs. The report-date-forward comparison fitted 191 patients with a PSG/report date in 2025 or earlier and assessed 64 with a later PSG/report date from April through June 2026. This is a chronological split by the available clinical date, not proof that all facial scans were acquired in those periods. The later group informed candidate development, so this is a temporal development comparison, not independent validation.

AUROC used continuous scores. Random-split mean, range, and fifth percentile describe 15 overlapping resamples, not 15 independent experiments; P05 is not a 95\% confidence bound. For the 64-patient later-period clinical comparison, an exploratory paired, outcome-stratified patient bootstrap resampled both score vectors on the same patient indices 10,000 times (seed 20261204), keeping the fitted models and the positive/negative counts fixed. Its percentile limits describe assessment-sample variation under those conditions, not refitting or historical model-selection uncertainty. No comparable interval was estimated for the overlapping random splits. A change in severe-OSA prevalence alone does not mathematically change AUROC if the score distributions conditional on outcome are unchanged. No clinical decision threshold or individual-risk calibration was established; archived Brier diagnostics alone do not establish calibration.

The principal table compares complete, ordinal, and bounded-residual scores. A separate fixed-seed sensitivity analysis uses its own 15 matched random splits and chronological comparison to assess the complete model, a retrained clinical stack, and clinical XGBoost. A further stress test masks facial and source inputs in the fixed complete model, which can change route eligibility. Each model difference is interpreted within its own assessment protocol. These are retrospective development assessments.

\subsection{Software reproducibility}
The fitted Python model was exported to a single ONNX graph. Parity evaluation loaded the 31-column matrices in the graph's prescribed order and compared Python and ONNX outputs. The published methods describe the measurement families and evaluation design. Exact independent reproduction requires authorized access to the ordered input contract, implementation, and fitted model artifacts in the controlled package. Patient-level labels and predictions are not included in the manuscript package. The research ranker rejects missing reliability-registry entries. A post-analysis maintenance change additionally rejects nonfinite registry estimates before weight construction; the reported model fits, AUROCs, and ONNX export were not recomputed with that change.
Reported numerical results were checked against versioned aggregate artifacts and source code.
OpenAI ChatGPT and Codex assisted with manuscript organization, language, code review, and LaTeX preparation; Google Gemini and Alibaba Qwen supplied editorial suggestions, and Perplexity AI supported literature discovery, using manuscript text and aggregate information. The lead author checked the resulting statements against the research record and primary literature. Reported numerical study results were traced to versioned aggregate artifacts rather than model-generated prose; exact model identifiers were not retained.

\section{Results}
\subsection{Analytic sample and feature availability}
Of 286 archived matrix rows, 255 met the analysis eligibility rules. In the forward analysis 191 earlier-dated patients were available for fitting and 64 later-dated patients for assessment. The later group had a higher proportion of AHI $>30$ (30/64, 46.9\% versus 63/191, 33.0\%), a higher ESS median (9.5 versus 5.0), and a higher proportion of men (52/64, 81.3\% versus 128/191, 67.0\%). Feature-panel completeness was also higher in the later group (Table~\ref{tab:cohort}). A post hoc, read-only check of the four shape-route inputs found complete availability in 169/191 earlier and 63/64 later patients. These differences describe a change in the analyzed case mix and feature availability; they do not identify its cause or establish when each face scan occurred. A finite face-panel value denotes availability, not repeatability or source equivalence.

\begin{table}[htbp]\centering\caption{Clinical characteristics and feature availability in the model-development matrix.}\label{tab:cohort}\small
\resizebox{\linewidth}{!}{\begin{tabular}{p{2.95in}ccc}\toprule
Characteristic & Total n=255 & Earlier n=191 & Later n=64 \\\midrule
AHI $>30$, n (\%) & 93 (36.5) & 63 (33.0) & 30 (46.9) \\
Age, median (IQR), y & 36 (30--44) & 34 (29--43) & 39 (32--46) \\
Male sex, n (\%) & 180 (70.6) & 128 (67.0) & 52 (81.3) \\
BMI, median (IQR), kg/m$^2$ & 26.00 (22.90--29.25) & 25.90 (22.60--28.95) & 26.85 (23.85--29.65) \\
Neck, median (IQR), cm & 37 (34--40) & 37 (34--40) & 38 (36--40.25) \\
ESS, median (IQR) & 6 (4--10) & 5 (4--8) & 9.5 (7--13) \\
ESS observed, n (\%) & 230 (90.2) & 166 (86.9) & 64 (100) \\
Frontal panel complete, n (\%) & 229 (89.8) & 166 (86.9) & 63 (98.4) \\
Coffee panel complete, n (\%) & 211 (82.7) & 153 (80.1) & 58 (90.6) \\
Multiview static panel complete, n (\%) & 232 (91.0) & 169 (88.5) & 63 (98.4) \\\bottomrule\end{tabular}}
\par\smallskip\begin{minipage}{\linewidth}\footnotesize IQR, interquartile range. Earlier patients had PSG/report-derived dates in 2025 or earlier; later patients had dates from April through June 2026. These are not verified face-scan dates for every patient. The two periods are mutually exclusive. No eligible records were available from January through March 2026; the reason for this gap was not established from the retained records. Complete panel means all features of that panel in the deployed 31-input graph were finite before imputation. Counts were recomputed read-only from the 286-row source matrix after applying valid-AHI and date rules; individual records are not included here.\end{minipage}\end{table}

\subsection{Discrimination depended on evaluation design}
In the principal 15-split analysis, complete-model mean AUROC was 0.811, random-split fifth percentile 0.746, and temporal-development AUROC 0.778. The ordinal comparator gave 0.771, 0.712, and 0.751 (Table~\ref{tab:performance}). The complete model ranked better than this comparator in these assessments, but the comparison neither isolates the facial contribution nor accounts for historical recipe selection.

\begin{table}[htbp]\centering\caption{AHI $>30$ discrimination under the principal evaluation protocol.}\label{tab:performance}\small
\begin{threeparttable}\begin{tabular}{lrrr}\toprule
Score & Random mean & Random P05 & Temporal forward \\\midrule
Ordinal baseline & 0.7713 & 0.7117 & 0.7510 \\
Complete multimodal & 0.8108 & 0.7457 & 0.7784 \\
Bounded residual, $\delta=0.20$ & 0.7763 & 0.7178 & 0.7598 \\
Bounded residual, $\delta=0.50$ & 0.7833 & 0.7211 & 0.7667 \\\bottomrule\end{tabular}
\begin{tablenotes}\footnotesize\item P05 is the fifth percentile across 15 repeated patient-level random splits. Temporal forward denotes training on 2025-or-earlier PSG/report-dated records and assessment in the April--June 2026 PSG/report-dated group; it does not establish each face-scan date. Values are taken from the versioned aggregate candidate report, without re-estimation for this manuscript.\end{tablenotes}\end{threeparttable}\end{table}

\subsection{Matched comparison with clinical-only models}
In a separate fixed-seed sensitivity analysis, random mean AUROC was 0.824 for the complete model and 0.829 for a retrained clinical stack (complete minus clinical, $-0.005$); the corresponding forward values were 0.787 and 0.745 ($+0.042$; exploratory paired bootstrap 95\% percentile interval, $-0.042$ to $+0.129$). The latter comparison included 30 positive and 34 negative patients. Each difference compares models within the same assessment design; the random and forward results are not subtracted from one another. The interval does not account for historical development contact with the later group, and the overlapping random-split difference has no paired interval; both comparisons remain descriptive. In a separate missing-input stress test, masking facial inputs in the fixed complete model lowered discrimination and also changed route eligibility. This is not the effect of adding morphology to an otherwise identical classifier.

\begin{table}[htbp]\centering\caption{Fixed-seed sensitivity analysis: retrained clinical-only comparator.}\label{tab:ablation}\small
\begin{threeparttable}\begin{tabular}{lrrr}\toprule
Score & Random mean & Random P05 & Temporal forward \\\midrule
Complete model & 0.8239 & 0.7930 & 0.7873 \\
Clinical stack & 0.8288 & 0.7828 & 0.7451 \\
Clinical XGBoost & 0.7999 & 0.7582 & 0.7520 \\\bottomrule\end{tabular}
\begin{tablenotes}\footnotesize\item This analysis used a separate fixed set of splits from Table~\ref{tab:performance}; the two random means are not interchangeable. Face-masking was evaluated separately because it can change route eligibility.\end{tablenotes}\end{threeparttable}\end{table}

\begin{figure}[t]\begin{adjustwidth}{-\extralength}{0cm}\centering
\includegraphics[width=\linewidth,height=0.47\textheight,keepaspectratio]{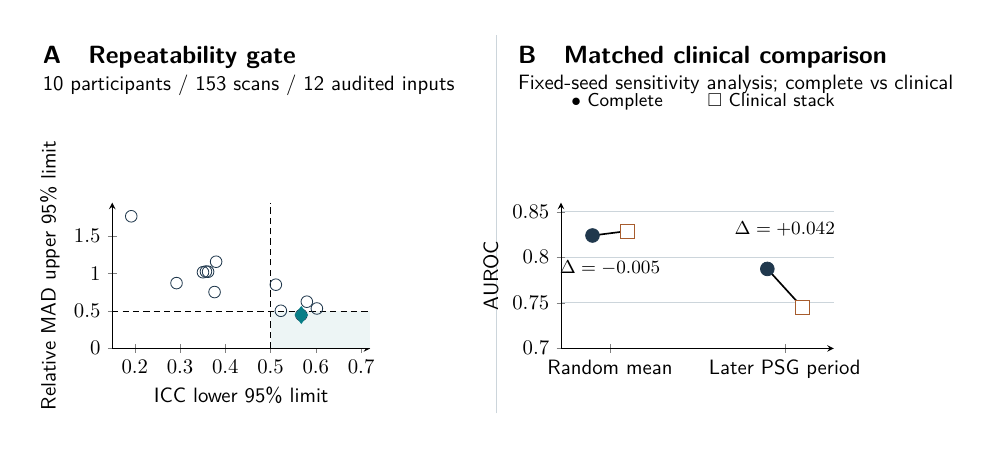}
\caption{Separate repeatability and model-comparison evidence. (A) In ten people and 153 scans, one of 12 audited deployed multiview inputs passed both confidence-limit gates (ICC lower 95\% limit $\geq0.50$ and relative-MAD upper 95\% limit $\leq0.50$); the shaded lower-right region marks the joint gate. The one unaudited deployed multiview input is not plotted. (B) Within each fixed-seed sensitivity design, a line connects complete-model and retrained clinical-stack summary AUROCs: random mean 0.824 versus 0.829 ($\Delta=-0.005$), and later PSG/report-dated assessment 0.787 versus 0.745 ($\Delta=+0.042$). Connectors compare model summaries within a design, rather than individual patients or changes between designs. The later paired bootstrap interval is reported in the text; the random mean has no corresponding interval.}\label{fig:evidence}
\end{adjustwidth}\end{figure}

Across these 15 sensitivity splits, complete-versus-clinical stack Pearson correlation averaged 0.819 and Spearman correlation averaged 0.804. The complete model exceeded the clinical stack in seven of 15 paired random assessments; split-level AUROC differences ranged from $-0.054$ to $+0.042$, with mean $-0.005$. Its later-period AUROC exceeded the clinical stack by 0.042 in one 64-patient assessment. Repeated assessments reuse patients and are not independent replications; these descriptive contrasts do not establish a stable facial increment or identify a specific OSA biomarker.

\subsection{Repeatability of deployed multiview inputs}
The repeat-scan registry contained 10 people and 153 scans. Twelve of the 13 deployed multiview-static inputs could be matched to audit estimates; one remained unaudited. All 12 matched inputs passed the point-estimate screen, but only one passed the joint confidence-limit gate (Figure~\ref{fig:evidence}A): an indexed mesh distance normalized by frame RMS radius, with ICC lower 95\% limit 0.568 and relative-MAD upper 95\% limit 0.447. Several audited inputs are median and trimmed-mean summaries of the same underlying geometry, so 12 denotes model input columns rather than 12 independent anatomical measurements. The contrast between the point-estimate and confidence-limit screens reflects limited precision with ten people and unequal scan counts; it is not a test of prediction stability across repeat scans.

\subsection{Other model comparisons and software agreement}
Bounded face-residual variants did not exceed the complete model in the reported principal assessments (Table~\ref{tab:performance}). Exploratory sequence descriptors were omitted from the exported graph. The correction series was used during development and is not an independent repeatability validation of the deployed inputs.

The maximum absolute difference between ONNX and Python scores was $1.44\times10^{-7}$ on 255 training-matrix rows. Their AUROC of 0.8735 is an in-fit result. This check establishes software agreement on the tested rows and is reported separately from the held-out discrimination estimates.

\section{Discussion}
The integrated mobile facial and clinical system demonstrated favorable retrospective discrimination of severe OSA, with mean AUROC 0.811 across repeated random splits and 0.778 in the chronological development comparison. It also exceeded the ordinal baseline in the principal assessments. In the separate matched sensitivity protocol, the complete model and the strong retrained clinical stack had comparable random-split mean AUROCs, while the complete model achieved a 0.0422 higher AUROC in the later-period assessment. Together with favorable repeatability point estimates for all 12 audited deployed multiview inputs, these findings support continued development of an integrated mobile phenotyping approach.

The matched clinical comparison provides an informative estimate of the potential incremental value of the implemented system. Across 15 overlapping random splits, the complete model exceeded the clinical stack in seven, with a mean difference of $-0.0049$ and a range from $-0.054$ to $+0.042$. The positive later-period contrast is encouraging, although its exploratory paired interval includes zero and the random-split mean difference has no paired interval. The later group differed in case mix and feature availability and had informed development; consequently, the chronological result does not establish an independent validation, an isolated temporal effect, or a contribution attributable to facial anatomy alone. The $+0.0422$ contrast compares two systems on the same later-period patients.

The repeat-scan audit identifies a useful starting point for further measurement optimization: all 12 matched inputs passed the exploratory point-estimate screens, and one met the more stringent joint confidence-limit criteria. The distinction is important because ten participants provide limited between-person precision despite 153 scans, and related consensus summaries are not independent confirmations. A nonpassing confidence-limit gate does not establish that an input is unusable. Continuous reliability-based scaling permits graded treatment of measurement uncertainty; its incremental predictive benefit requires a matched scaling ablation. The audit characterizes input-level repeatability rather than prediction-score stability across rescans.

Acquisition source and feature availability are components of the evaluated system. The acquisition-source indicator represents provenance, and incomplete shape inputs can activate an ESS-and-sex route instead of the morphology-assisted route. Overall AUROC includes both within-route and cross-route positive--negative pairs. Because 63/64 later-period patients had complete route inputs, switching to the incomplete-input route was rare in that comparison; route-specific concordance cannot be characterized reliably from one incomplete-route patient, so the matched model contrast cannot be assigned to route composition alone. The face-masking stress test changes both available information and potentially the active rule, so its effect cannot be assigned solely to facial morphology. Prior studies used different imaging representations and clinical endpoints~\cite{eastwood2020,hanif2021,monna2022,su2023,park2025,zhang2023}; their results provide context rather than a performance ranking for this mobile system.

Interpretation is constrained by the retrospective sample, historical feature and recipe selection, use of the later group during development, missingness that differed by source, and incomplete agreement between measurement sources. The full recruitment flow and PSG scoring conventions could not be reconstructed; scan-to-PSG intervals were known only for part of the cohort. Acquisition intervals and device strata in the repeat-scan audit were not verified. These limitations affect the participant, predictor, outcome, and analysis domains considered by PROBAST+AI~\cite{probast2025}. Individual-risk calibration, a clinical decision threshold, and effects on referral decisions were not evaluated; the present AUROCs describe discrimination.

A subsequent evaluation can build on this implementation by locking acquisition, source handling, the model specification, and a strong clinical comparator before assessment. Collecting repeated measurements and prediction outcomes in the same evaluation cohort would allow measurement stability, paired model differences, and the burden of additional facial acquisition to be considered together.

\section{Conclusions}
The integrated mobile 3-D facial and clinical prediction system achieved favorable retrospective discrimination of severe OSA, with mean AUROC 0.811 across repeated random splits and 0.778 in the chronological development comparison. Matched clinical comparisons showed comparable random-split discrimination and a positive exploratory later-period difference. The separate deployed-input audit found favorable repeatability point estimates across all 12 matched inputs, while confidence-bound evidence was more limited. These findings support the technical feasibility of mobile 3-D facial phenotyping and establish a quantitative foundation for a locked-model, independent evaluation of incremental discrimination and prediction stability across repeated acquisitions.

\noindent\textbf{Abbreviations:} AHI, apnea--hypopnea index; AUROC, area under the receiver operating characteristic curve; BMI, body mass index; ESS, Epworth Sleepiness Scale; ONNX, Open Neural Network Exchange; OSA, obstructive sleep apnea; PSG, polysomnography.

\section*{Author Contributions}
C.T. conceived the study, developed the methods and software, performed the analysis and visualization, and drafted the manuscript. Y.-C.M. and J.-H.J. supervised the work and provided substantive methodological and manuscript review. E.M. reviewed and edited an earlier draft. All four authors contributed to review and editing.
\section*{Funding}
AirwayAI Medical Technology Co., Ltd. supported this research.
\section*{Ethics Approval and Consent}
\begin{sloppypar}
The TMU-Joint Institutional Review Board approved the related sleep-breathing AI protocols N202501030 (14 February 2025; protocol V1/20241224) and N202507098 (22 August 2025; protocol V1/20250627). The approved N202501030 protocol included smartphone frontal/profile craniofacial imaging, clinical and questionnaire data, and PSG-derived AHI; its principal comparison concerned an app-derived snoring index. The present linked PSG and face-scan analysis and the separate repeat-scan analysis used data collected and handled under the applicable institutional approvals. Approval documentation is retained by the responsible study custodian.

Informed consent for study participation and use of the corresponding records was obtained under the applicable TMU-JIRB-approved procedures. The associated consent records are retained by the responsible study custodian. No identifiable participant images are published.
\end{sloppypar}
\section*{Data Availability}
Participant-level clinical and facial records are not publicly available because they contain sensitive health and biometric information. Aggregate results supporting the reported findings are presented in this manuscript. Study-specific implementation scripts and trained model weights are not publicly released because they contain proprietary research and product information. The corresponding author cannot independently authorize access to the participant-level records.
\section*{Acknowledgments}
The authors thank the clinical and sleep-laboratory teams who supported participant coordination and PSG reporting, and the technical personnel who supported face-scan acquisition and secure data handling. No directly identifying clinical records were uploaded to the generative AI services disclosed in Methods. The human authors remain responsible for the manuscript.
\section*{Competing Interests}
Cheney Tsai has a paid research and development role with AirwayAI Medical Technology Co., Ltd.; Ethan Ma is a director; Yung-Chang Ma is the chief executive officer; and Jheng-he Jhuang is the chief technology officer. AirwayAI has a commercial interest in the screening technology evaluated in this study.
\begingroup\footnotesize
\bibliographystyle{unsrt}
\bibliography{references}
\endgroup
\end{document}